\documentclass[runningheads]{llncs}

\usepackage[T1]{fontenc}

\usepackage{booktabs}
\usepackage{multirow}
\usepackage{adjustbox}
\usepackage{algorithm}
\usepackage{algorithmicx}
\usepackage{algpseudocode}
\usepackage{amsmath}
\usepackage{array}
\usepackage{makecell}
\usepackage{subcaption}

\floatname{algorithm}{Algorithm}

\usepackage{graphicx}
\usepackage{float}
\usepackage{colortbl}
\usepackage{url}

\begin{document}

\title{Evolutionary algorithms for
the optimization of irrigation systems}
\titlerunning{MOEA for irrigation systems}

\author{Nicolás Buero\inst{1}
\and
Joaquin Tomás\inst{1}
\and
Diego Rossit\inst{2}\orcidID{0000-0002-8531-445X} \and
Sergio Nesmachnow\inst{1}\orcidID{0000-0002-8146-4012}}
\authorrunning{Buero, Tomás, Rossit and Nesmachnow}
\institute{Universidad de la República, Uruguay\\
\email{\{nicolas.buero,joaquin.tomas,sergion\}@fing.edu.uy}\\
\and
Department of Engineering, INMABB, Universidad Nacional del Sur-CONICET, Argentina\\
\email{diego.rossit@uns.edu.ar}}
\maketitle             
\vspace{-15pt}

\begin{abstract}
This article presents a method based on evolutionary algorithms to optimize an automated irrigation system that accounts for multiple factors relevant to efficient water management. The proposed solution models various types of sprinklers and adapts to parameters such as soil absorption capacity and the specific water requirements of each crop. Using a vector representation to determine sprinkler positions and operating times, the method aims to reduce both over- and under-irrigation. System performance is evaluated through fitness functions incorporating application efficiency and water balance, while also minimizing the number of sprinklers required to achieve the target irrigation conditions.
Results show that the proposed approach consistently outperforms the greedy baseline, achieving comparable irrigation deficits with costs reduced by more than 50\%. Moreover, the %
proposed evolutionary algorithm identifies compromise solutions that extend the range of trade-offs beyond those attainable with baseline heuristic methods.
\keywords{Evolutionary algorithms \and automated irrigation \and water management \and sprinkler optimization \and smart cities}
\end{abstract}

\section{Introduction}
\label{sec:introduccion}
Efficient water use is a key challenge in modern agriculture, particularly in irrigation systems where water balance and adaptation to variable conditions are critical. Inadequate management of the water resource can lead to both over-irrigation and under-irrigation, negatively impacting crop yield and wasting valuable resources. Thus, efficiently managing irrigation is a crucial element for sustainable agricultural production~\cite{Velasco2019}.

Smart systems in agriculture integrate advanced technologies such as computational intelligence, Internet of Things (IoT), and big data analytics to optimize farming processes. This technology integration enables data-driven decisions, improves crop yield, reduces resource wastage, enhances sustainability, and streamlines operations. Among the many applications—precision farming, crop monitoring, pest detection, and supply chain optimization—the management of irrigation systems stands out as a key factor for increasing productivity and sustainability in the agricultural sector~\cite{Kumar2024}.

A recent survey on the application of computational intelligence for smart irrigation systems acknowledged that few articles have studied the efficacy of evolutionary algorithms (EAs) for the intelligent design of irrigation systems~\cite{Younes2024}.
In this line of work, this article addresses the optimization of irrigation in agricultural systems by modeling the field as a grid of plots with different water requirements and soil conditions, using different types of sprinklers to control water distribution. The goal is to minimize both the total number of sprinklers and the deviation from the optimal amount of water in each plot. A multi-objective approach is applied, using the Non-dominated Sorting Genetic Algorithm II (NSGA-II) \cite{deb2002fast} to explore efficient trade-offs between cost (in terms of number of sprinklers) and water usage.

This article presents a multiobjective evolutionary approach for automated irrigation optimization, integrating realistic parameters such as soil absorption capacity and crop-specific tolerances. Using a vector representation to encode sprinkler positions and operating times, the method seeks to reduce both over- and under-irrigation while maintaining optimal water balance.

The main results and contributions of the research include: %
i) the formulation of irrigation scheduling and sprinkler allocation as a multi-objective optimization problem;
ii) the design of a tailored solution encoding and evolutionary operators for realistic irrigation settings;
iii) the experimental comparison with a baseline greedy heuristic, showing that the proposed approach achieves comparable irrigation deficits with more than 50\% cost reduction; and iv) the identification of compromise solutions that balance water efficiency and cost beyond the range attainable by simple heuristics.

The article is organized as follows. Section \ref{sec:problem_description} describes the irrigation system environment and the formulation of the problem. 
Section \ref{sec:related_work} reviews the related work on irrigation optimization and computational intelligence approaches. 
Section \ref{sec:resolution_methodology} details the proposed resolution methodology, including the evolutionary operators specifically designed for this problem. 
Section \ref{sec:experimental_evaluation} presents the experimental evaluation and discusses the obtained results. 
Finally, Section \ref{sec:conclusions} outlines the conclusions and future research directions.

\section{Problem description}
\label{sec:problem_description}

This section describes the considered automated irrigation optimization problem.

\subsection{Problem model}

The problem studies two relevant aspects of automated irrigation systems: infrastructure deployment and automated operation. The first goal is to decide the location and type of sprinklers to install in a given crop field and the second goal is to determine for how long to operate each installed sprinkler within a fixed irrigation window. This way, the considered problem optimizes both agronomic and economic criteria.

The problem model considers the field represented as an $N$$\times$$N$ grid of plots, each plot with a size of $10\,\text{m}$$\times$$10\,\text{m}$. The considered irrigation window was defined to six hours and all water volumes are expressed in liters per six hours.
The Manhattan distance is applied to describe the sprinkler coverage in the grid.

\subsection{Mathematical formulation}

The elements considered for the irrigation optimization problem are:
\begin{itemize}
    \item A set of sprinklers of two different types, with different acquisition and installation costs, and different irrigation ranges. A type 1 sprinkler irrigates $X$ liters per minute on the current plot and $X \cdot \alpha$ liters per minute on adjacent plots at Manhattan distance 1. The cost of each type 1 sprinkler is one monetary unit. A type 2 sprinkler has the same irrigation capabilities as type 1, but it also irrigates $X \cdot \beta$ liters per minute at Manhattan distance 2. The cost of each type 2 sprinkler is two monetary units. For both types, $1 > \alpha > \beta > 0$.
    \item A set of plots $(i,j)$ with two relevant hydric properties: the field capacity \(H_{\text{field}}(i,j)\) is the maximum amount of water the soil in plot $(i,j)$ can retain~\cite{DeOliveira2015}, and the wilting point \(H_{\text{wilting}}(i,j)\) is the minimum water content before plants can no longer absorb it~\cite{Tolk2003}. The water stored in the soil that is available to the plants is comprehended between the field capacity and the wilting point.
    \item A set of crops \(\text{crop}(i,j)\)
    to be planted in each plot \((i,j)\). The crop contributes a net water requirement \(R_{\text{crop}}(i,j)\) (liters per six hours) and two tolerance exponents \(\gamma^{+}_{\text{crop}(i,j)}\) and \(\gamma^{-}_{\text{crop}(i,j)}\) used to weight over- and under-irrigation. Additionally, weights \(E_{i,j}\ge 0\) are considered to modulate even distribution across plots, favoring, for example, 10 plots with deviation \textit{w} rather than a single plot with deviation 10 × w, as the latter could risk damaging the entire crop in that plot, which is undesirable.
    \end{itemize}

For each plot, a set of decision variables are considered: 
\begin{itemize}
  \item \(\delta(i, j)\in\{0,1,2\}\) indicates the type of sprinkler installed (0 represents that no sprinkler is installed on plot $(i,j)$).
  \item \(t_{i,j}\in[0,\mathcal{T}]\) defines the activation time in minutes within the six-hour window \(\mathcal{T}=360\). If \(\delta(i, j)\) = 0 then \(t_{i,j}=0\).
\end{itemize}

The plot-level target water ($W_{\text{opt}}$) is defined considering  the soil availability and the crop water demand, according to Equation~\ref{eq:Wopt}, where all quantities are expressed in liters per six hours at the plot scale.

\begin{equation}
 W_{\text{opt}}(i,j) \;=\; \big(H_{\text{field}}(i,j)-H_{\text{wilting}}(i,j)\big) + R_{\text{crop}}(i,j). 
 \label{eq:Wopt}
\end{equation}

The considered problem proposes the simultaneous optimization of two relevant objectives: minimizing the total installation and operation cost for all sprinklers and minimizing the irrigation deficit, i.e., the difference between the optimal $W_{opt}(i, j)$ and actual $W_{real}(i, j)$ water received by each plot, penalizing over- and under-irrigation according to crop type and soil capacity. 

The total cost is defined by Equation~\ref{Eq:cost}, where \(\delta(i, j)\) indicates the type of sprinkler in plot \((i, j)\), and 0 if no sprinkler is installed.

\begin{equation}
    \label{Eq:cost}
    \sum_{(i,j) \in \text{plots}} C_{\delta(i, j)} + P_{\text{border}} + P_{\text{activation}}
\end{equation}

Terms $P_{\text{border}}$ and $P_{\text{activation}}$ in Equation~\ref{Eq:cost} correspond to penalizations introduced to capture practical inefficiencies.
First, a constant penalty of 3 cost units is assigned when a sprinkler is located on the border of the field ($P_{\text{border}}$). This value reflects the fact that sprinklers placed at the edge or in corners inevitably irrigate areas outside the cultivation zone. Empirical reasoning suggests that nearly half of the discharged water is lost in such cases, and therefore an additional cost is introduced to discourage solutions that overuse boundary sprinklers. 
The chosen value of 3 units was determined in preliminary tests as a compromise: sufficiently large to discourage excessive use of boundary sprinklers, yet not prohibitive when their placement is necessary to ensure adequate coverage.
Second, a penalty is introduced for sprinklers operating with short activation times ($P_{\text{activation}}$), defined as 7 minutes or less. Such short cycles are considered operationally inefficient, as frequent switching increases wear and reduces system effectiveness. The 7-minute threshold was selected as the minimum practical activation time, following typical irrigation practices in small-scale field management~\cite{sprinkler_time} Then, $P_{\text{activation}} = 0$ for activation times larger than 7 minutes.
To model the effect of the $P_{\text{activation}}$ smoothly rather than with a rigid threshold, we adopt the function $\frac{(10 - activationTime)}{2}$.
This linear formulation increases the penalty as activation time decreases: at 7 minutes the penalty equals 1.5 units, while at 0 minutes (a theoretical extreme) it reaches 5 units. In this way, the optimizer is discouraged from exploiting unrealistically short activation times while still retaining flexibility around the threshold.

On the other hand, the irrigation deficit is defined by Equation~\ref{Eq:irrigation_deficit},

\begin{equation}
    \sum_{(i,j) \in \text{plots}} E_{i,j} \times \left| \frac{W_{\text{real}}(i, j) - W_{\text{opt}}(i, j)}{W_{\text{opt}}(i, j)} \right|^{\gamma_{\text{crop}(i,j)}} 
 \label{Eq:irrigation_deficit}
\end{equation}

In Equation \ref{Eq:irrigation_deficit},
\( W_{\text{real}}(i, j) \) is the amount of water actually distributed to plot \((i, j)\), calculated based on the sprinklers covering that plot and their operating times (the product of the flow rate and the activation time for each sprinkler), $E_{i,j}$ are the modulation weights for plot $(i,j)$, and the exponent \(\gamma_{\text{crop}(i,j)}\) is defined by Equation~\ref{Eq:exponent}. The normalization by \(W_{\text{opt}}\)  prevents plots with intrinsically higher demands from dominating the objective function. 

\begin{equation}
    \label{Eq:exponent}
    \gamma_{\text{crop}(i,j)} = 
    \begin{cases}
        \gamma^{+}_{\text{crop}(i,j)}, & W_{\text{real}}(i,j) \ge W_{\text{opt}}(i,j), \\
        \gamma^{-}_{\text{crop}(i,j)}, & W_{\text{real}}(i,j) < W_{\text{opt}}(i,j).
    \end{cases}
\end{equation}

\section{Related work}
\label{sec:related_work}

EAs have been applied to computationally complex problems characterized by combinatorial decision variables, uncertainty, and non-convex search spaces, where obtaining high-quality solutions within reasonable computing times is essential~\cite{nesmachnow2014overview}. Furthermore, their multiobjective extensions  have demonstrated strong performance in addressing trade-offs among conflicting objectives~\cite{zitzler2000comparison}, making them suitable for real-world applications such as the optimization of irrigation systems within the broader framework of computational intelligence.

Ferhat et al.~\cite{Ferhat2021} reviewed the state of the art of the application of 
EAs
for the design of IoT-based smart irrigation systems. 
The proposals were classified and categorized according the type of EA, hardware platforms used in the implementation, and specific problems addressed.
Strategies to improve computational efficiency using parallel-distributed computing platforms were also reviewed. Specific focus was put on the optimization of the spatial deployment of irrigation infrastructure and their impact on water savings. The survey also acknowledged the lack of real-world implementations and deployments that allow determining the practical validation of the proposed approaches.

Suresh et al.~\cite{Suresh2022} proposed a smart irrigation system including IoT for soil and weather monitoring, deep learning for forecasting future values of
soil and weather variables and clustering, and an evolutionary approach for classification.
The system was evaluated over synthetic datasets, achieving a high accuracy of 0.971, suggesting an effective  utilization of the water resource and outperforming simpler methods. No evaluation on real scenarios was reported.

Other approaches for smart irrigation systems have relied in computational intelligence. Munire et al.~\cite{Munir2018} introduced a smart irrigation system using IoT for efficient water and
energy management in tunnel farming. The architecture included low-cost sensors to monitor and measure different weather and soil indicators, a database of daily water needs for different crops, and a mobile app to automate irrigation. The system was evaluated on a small scenario, showing good capabilities for improving water and energy utilization and outperforming a manual approach and other similar sensor-based approaches. No generalization on realistic farming scenarios was reported. The system provides an affordable option for resource-constrained scenarios with limited access to more sophisticated infrastructure.
Later~\cite{Munir2021}, the authors extended the approach to make use of ontology-based reasoning and a k-nearest neighbors (kNN) method to make the final decision about irrigation. The system was proposed to be deployed on the edge, to reduce the need for processing on IoT-based nodes and the latency of data communications. The accuracy of the model was evaluated using random data, but no real validation was presented.

Thus, despite promising results, most applications of EAs and computational intelligence in smart irrigation remain limited to simulations or synthetic datasets. This lack of real-world validation restricts understanding of their practical effectiveness. Our work addresses this gap by applying the approach to a realistic irrigation problem, demonstrating its feasibility and impact under realistic conditions.

\section{Resolution methodology}
\label{sec:resolution_methodology}

This section presents the resolution methodology, including the solution representation, the main features of the proposed MOEA, the evolutionary operators and the greedy algorithm.

\subsection{Solution representation}

In the solution representation, a plot is encoded as a vector of length $(N$$\times$$N)$$\times$$2$, where the field is modeled as an $N$$\times$$N$ matrix of vectors (plots) and stored in row-major order. 
The first $N$$\times$$N$ entries of the matrix specify the sprinkler configuration in each plot: a value of 0 denotes no sprinkler, while values 1 and 2 indicate the presence of sprinklers of type~1 or type~2, respectively. The remaining $N$$\times$$N$ entries represent the activation times (in minutes) assigned to each sprinkler, defining how long it remains active.  

\begin{figure}[h]
\vspace{-0.5cm}
\centering
\includegraphics[width=0.4\textwidth]{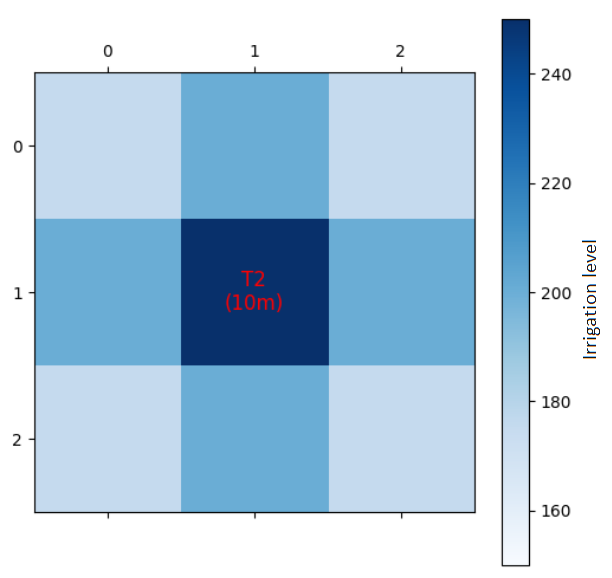}
\caption{Irrigation map example.}
\label{fig:example-irrigation}
\vspace{-0.5cm}
\end{figure}

Fig.~\ref{fig:vector-example-irrigation} illustrates this encoding for a $3$$\times$$3$ field, where the solution vector contains 18 entries: the first nine define sprinkler placement and type, and the last nine correspond to activation times, expressed in minutes. 
Fig.~\ref{fig:example-irrigation} shows how this vector representation translates into the actual irrigation

\begin{figure}[h]
\centering
\[
\underbrace{
\begin{bmatrix}
0 & 0 & 0 & 0 & 2 & 0 & 0 & 0 & 0
\end{bmatrix}
}_{\text{\normalsize Sprinkler types}}
\underbrace{
\begin{bmatrix}
0 & 0 & 0 & 0 & 10 & 0 & 0 & 0 & 0
\end{bmatrix}
}_{\text{\normalsize Activation times}}
\]
\caption{Vector representation of a $3\times3$ field with a single type 2 sprinkler in the center, active for 10 minutes.}
\label{fig:vector-example-irrigation}
\vspace{-0.5cm}
\end{figure}

\subsection{The proposed multiobjective evolutionary algorithm}

This article applies the Non-dominated Sorting Genetic Algorithm II (NSGA-II), proposed by Deb et al.~\cite{deb2002fast}, which is one of the most widely adopted multiobjective evolutionary algorithms (MOEAs). It improves upon its predecessor (NSGA) by introducing a fast non-dominated sorting approach, an elitist strategy, and a crowding distance mechanism to preserve diversity among solutions. 

The new features included in NSGA-II allow to efficiently approximate the Pareto front while maintaining a good distribution of trade-off solutions. Due to its balance between computational efficiency and solution quality, NSGA-II 
is a state-of.the-art
method for solving real-world multiobjective optimization problems.
The pseudocode of the proprosed NSGA-II for Irrigation System Optimization is presented in Algorithm~\ref{alg:nsga}.

{\small
\vspace{-0.3cm}
\begin{algorithm}[hbt!]
\caption{NSGA-II for Irrigation System Optimization\label{alg:nsga}}
\begin{algorithmic}[1]
\Require Initial population \(P\), maximum generations \(G\)
\Ensure Pareto front with optimal solutions

\State Initialize population \(P\)
\State Evaluate fitness (\textit{Total Cost}, \textit{Irrigation Deficit}) for each individual

\For{generation = 1 to \(G\)}
    \State \(fronts \gets \texttt{non\_dominated\_sorting}(P)\)
    \ForAll{\(front \in fronts\)}
        \State \texttt{calculate\_crowding\_distance}(\(front\))
    \EndFor
    \State \(parents \gets \texttt{binary\_tournament\_selection}(P)\)
    \State \(offspring \gets \emptyset\)
    \ForAll{\((parent1, parent2) \in \texttt{pairs}(parents)\)}
        \State \(child \gets \texttt{combined\_crossover}(parent1, parent2)\)
        \State \(child \gets \texttt{adaptive\_mutation}(child)\)
        \State \(offspring \gets offspring \cup child\)
    \EndFor
    \State Evaluate fitness of \(offspring\)
    \State \(P \gets \texttt{next\_generation\_selection}(P \cup offspring)\)
\EndFor
\State \Return \(\texttt{pareto\_front}(P)\)
\end{algorithmic}
\end{algorithm}
\vspace{-0.8cm}
}

\subsection{Evolutionary Operators}

The proposed MOEA uses specific evolutionary operators for mutation, crossover and selection.

\subsubsection{Mutation.}
Mutation affects not only the presence and type of sprinkler in a plot but also the activation duration of each sprinkler. Additionally, custom modifications to the default mutation were introduced, based on the knowledge of the optimization problem addressed. The mutation probability of each custom mutation operator is based on parameter $\mu$ of the default mutation.
The proposed custom operators include:
\begin{enumerate}
    \item \textbf{Move a sprinkler:} Changes the position of a sprinkler within the field. The sprinkler can only move to one of the eight surrounding positions, and the target plot must not already have a sprinkler. Both the sprinkler (maintaining its type) and its activation time are moved. The probability of application of this operator is \( \frac{\mu}{9} \).   
    \item \textbf{Merge sprinklers:} Combines adjacent sprinklers to form a more efficient unit, increasing their combined operating time and reducing the total number of sprinklers required. Given a plot with a sprinkler, the eight neighboring positions are randomly checked, and if a sprinkler is found, it is merged with the first one into a type 2 sprinkler with an activation time equal to the sum of both. The probability of application of this operator is \(\frac{\mu}{3}\).
    \item \textbf{Centralize sprinklers:} Relocates several sprinklers toward a central point to maximize uniform water distribution and minimize irrigation deficit in critical areas. Given a 3x3 block, all sprinklers and their times are removed, and a type 2 sprinkler is placed in the center with an activation time equal to the sum of all sprinklers’ activation times in that block. The probability of application of this operator is \( \frac{\mu}{9} \).
    \item \textbf{Place isolated sprinkler:} Introduces a sprinkler in an area lacking adequate irrigation, ensuring equitable and efficient water distribution. Given a 3x3 block with no sprinklers, a type 2 sprinkler with a low activation time is placed in the center. The probability of application of this operator is \(\frac{\mu}{3}\).
\end{enumerate}

\subsubsection{Crossover.}  
A custom crossover operator was implemented to better reflect the real constraints of the problem. The proposed operator defines an $m$$\times$$m$ block size used to exchange sections of two field solutions in the population (both sprinklers and activation times). Since solutions differ and may contain optimal sprinkler configurations in different areas of the field, this crossover operator is designed to effectively combine these solutions, leveraging local advantages without compromising overall integrity.
The number of individuals selected for reproduction (based on their fitness performance) is directly linked to the initial population size. Similarly, the number of offspring generated determines the proportion of the population replaced in each generation. Specifically, given a population size \(Z\), the candidate set size for reproduction is \(0.8Z\), and the number of individuals forming the next generation is \(0.7Z\).

\subsubsection{Selection.}  
Selection is carried out using a \textbf{dominance ranking} approach, where solutions are ordered according to the Pareto fronts generated to maintain population diversity. Solutions in higher fronts (better dominance) are prioritized as they represent more favorable trade-offs between objectives.
Within each front, the \textbf{Crowding Distance} metric is used to preserve diversity. This metric assesses how isolated a solution is relative to its neighbors in the same front. Solutions with higher crowding distances are prioritized as they help explore less dense areas of the objective space, preventing premature convergence to specific regions of the Pareto front. Note that this selection operator is the default one proposed by the NSGA-II algorithm.

\subsubsection{Population initialization.}

Preliminary tests revealed that initializing the population purely with randomly constructed solutions reduced the efficiency of the MOEA compared to a hybrid initialization strategy including solutions constructed by the greedy algorithm. To address this, $40\%$ of the initial population was generated using the greedy algorithm, providing a good balance between the relatively efficient solutions produced by the greedy method and the diversity introduced by random initialization.

\subsection{Greedy Algorithm}

A greedy algorithm was implemented as baseline heuristic for results comparison. The greedy
is designed to explore the field 
deciding at each step whether to place or remove a sprinkler, and determining the appropriate watering period under 
two conditions: improve the irrigation deficit and maintain the irrigation deficit but reduce the cost.

Additionally, a penalty was introduced when placing a sprinkler surrounded by others, where the probability of placement, even if it improves the irrigation deficit, depends on the number of adjacent sprinklers.

Given the conditions the greedy algorithm uses to place a sprinkler, the irrigation deficit is prioritized specifically against the total cost, so it is expected to obtain good solutions with respect to the watering objective.

The outline of the proposed greedy algorithm are described in Algorithm~\ref{alg:greedyIrrigationOptimization}.

{
\begin{algorithm}[hbt!]
\caption{Greedy Algorithm for Irrigation Optimization\label{alg:greedyIrrigationOptimization}}
\begin{algorithmic}[1]
\Require Dimensions \(n\), Soil information \textit{soilInfo}, Crop information \textit{cropInfo}, Costs by type \textit{costType1}, \textit{costType2},
Watering per minute \textit{wateringPerMinute}

\State Initialize sprinkler configuration and watering time matrix
\State Determine random number of iterations between 1 and 4

\For{each iteration}
    \State Generate random orders for indexes \(i\) and \(j\)
    \For{each index \(i\) in random order}
        \For{each index \(j\) in random order}
            \State Evaluate if placing or removing a sprinkler at \((i, j)\) improves or maintains irrigation deficit and reduces cost
            \State Apply penalty based on number of adjacent sprinklers
            \If{irrigation deficit improves \textbf{or} is maintained but cost improves}
                \State Decide to place or remove the sprinkler with probability adjusted by penalties
            \EndIf
        \EndFor
    \EndFor
    \State Print current configuration, cost, and irrigation deficit
\EndFor

\end{algorithmic}
\end{algorithm}
}

\section{Experimental evaluation\label{sec:experimental_evaluation}}

This section presents the computational experimentation 
of the proposed MOEA for the optimization of irrigation systems.

\subsection{Development and execution platform}

The algorithms were implemented in Java, using the jMetal framework for multi-objective optimization~\cite{Durillo2011}. Python and 
Matplotlib
were employed for visualization and performance analysis~\cite{matplotlib}. Experiments were performed in the high-performance infrastructure of National Supercomputing Center, Uruguay~\cite{Nesmachnow2019}.

\subsection{Problem instances}

For the experimental evaluation, a field divided into three crop zones is considered: rice in the lower half, and tomato (right) and potato (left) in the upper half. Two soil types were also modeled: loam in the lower half (rice area) and sandy soil in the upper half (tomato and potato areas). The characteristics of crops and soils are summarized in Table~\ref{tab:datosCultivos}.

\begin{table}[h]
\renewcommand{\tabcolsep}{6pt}
\small
\centering
\caption{Data of crops and soils in the tested instances\label{tab:datosCultivos}}
\begin{tabular}{lrrr c lrr}
\toprule
\multicolumn{4}{c}{\textit{crops}} & & \multicolumn{3}{c}{\textit{soils}} \\
\cmidrule{1-4}\cmidrule{6-8}
& \textit{W} & $\gamma^{+}_{crop}$ & $\gamma^{-}_{crop}$ & & &{$H_{\text{field}}$} & {$H_{\text{wilting}}$}\\
\cmidrule{1-4}\cmidrule{6-8}
Rice & 125 & 1.05 & 1.01 & & Sandy & 12.5 & 4.0\\ 
Potato & 150 & 1.03 & 1.01 & & Loam & 27.5 & 12.5\\ 
Tomato & 240 & 1.03 & 1.01 \\
\bottomrule
\end{tabular}
\end{table}

Two instance sizes were generated for experimentation: a small instance with $10$$\times$$10$ plots and a medium instance with $20$$\times$$20$ plots. Each position in the matrix was assigned a crop and soil type according to the defined quadrant structure (rice on loam soil in the lower half, potato on sandy soil in the top-left, tomato on sandy soil in the top-right). The corresponding properties of each crop (water requirements, tolerance parameters) and soil type (field capacity, wilting point) were stored in hash maps to allow efficient access during execution.

\subsection{Parameter tuning}

Different configurations of the genetic algorithm were tested to identify an appropriate setup. The parameters explored included population size (20, 40, and 70), crossover probability (0.3, 0.5, and 0.7), and mutation probability (0.01, 0.02, and 0.05), resulting in a total of $3$$\times$$3$$\times$$3 = 27$ combinations. These configurations were evaluated for small ($10$$\times$$10$ plots) and medium ($20$$\times$$20$ plots) instances different to the instances used for the computational experimentation.

The comparison between configurations 
analyzed
the resulting optimization criteria, extracting minimum, median, and average values for each objective. For each parameter configuration, 30 independent executions were performed, and the averages of the metrics/medians were computed to ensure statistical confidence. 
The stopping criteria was was set to 3,000,000 evaluations.

Based on the results, the selected configuration was a population size of 20, crossover probability of 0.7, and mutation probability of 0.02, which consistently achieved low minimum and median values for both objectives 
in 
the 
experiments.

\begin{figure}[!h]
\centering
\begin{subfigure}[c]{0.435\textwidth}
    \centering
    \includegraphics[width=\linewidth]{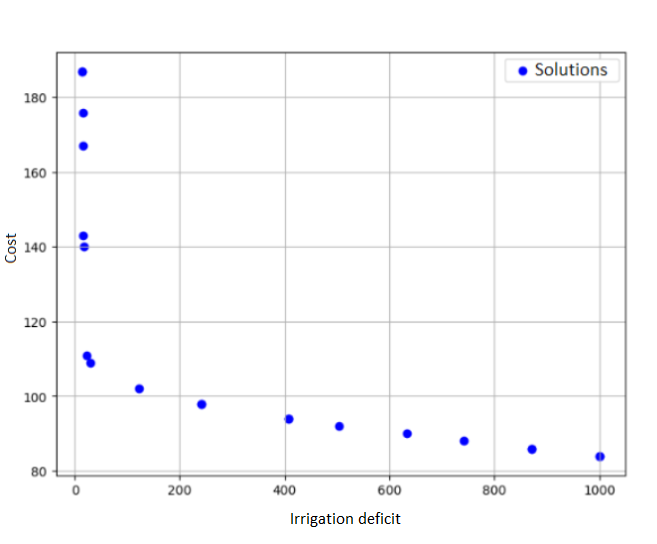}
    \caption{Pareto front (small instance)}
    \label{fig:pareto-chica}
\end{subfigure}
\hfill
\begin{subfigure}[c]{0.435\textwidth}
    \centering
    \includegraphics[width=\linewidth]{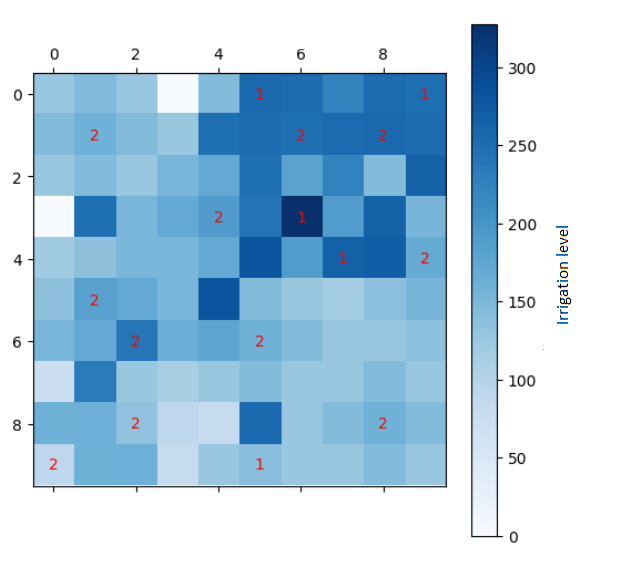}
    \caption{Irrigation map (small instance).}
    \label{fig:campo-pequeño}
\end{subfigure}
\setlength{\belowcaptionskip}{-3mm}
\caption{Pareto front and irrigation map for the small instance}
\label{fig:pareto-mapa-small}
\end{figure}

\begin{figure}[!h]
\centering
\begin{subfigure}[c]{0.435\textwidth}
    \centering
    \includegraphics[width=\linewidth]{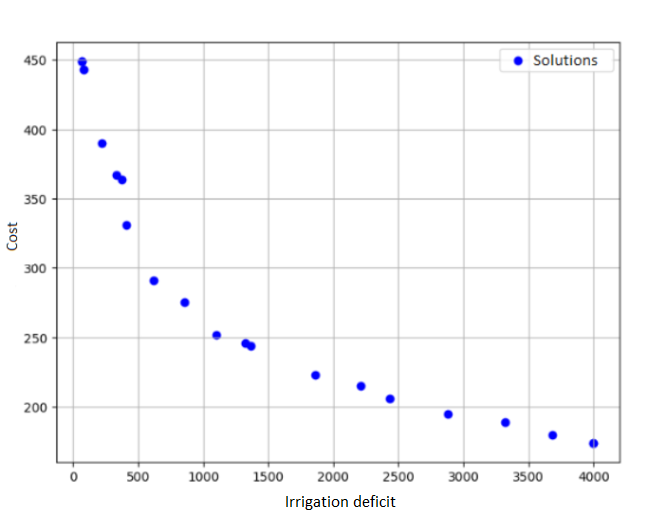}
    \caption{Pareto front (medium instance)}
\label{fig:pareto-mediana}
\end{subfigure}
\hfill
\begin{subfigure}[c]{0.435\textwidth}
    \centering
    \includegraphics[width=\linewidth]{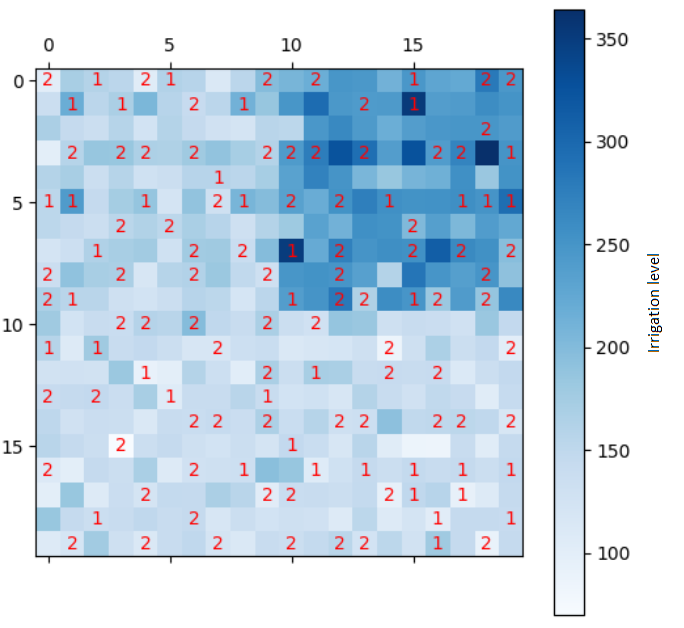}
    \caption{Irrigation map (medium instance)}
\label{fig:campo-mediano}
\end{subfigure}
\setlength{\belowcaptionskip}{-18pt}
\caption{Pareto front and irrigation map for the medium instance}
\label{fig:pareto-mapa-medium}
\vspace{-0.5cm}
\end{figure}

Figs.~\ref{fig:pareto-mapa-small} and~\ref{fig:pareto-mapa-medium} presents for small and medium instance respectively, the Pareto fronts and the irrigation maps for each plot, along with the position and type of sprinklers (indicated in the images).
The results confirm the ability of the algorithm to allocate more water to the top-right area of the field, which matches the water requirements of those sections, where tomato crops on sandy soil demanded higher water input than the rest of the field.
\vspace{-3mm}

\subsection{Numerical results}

The MOEA 
was executed 30 times
for each instance (small, medium, and large).
The solutions computed in each execution were ordered from the smallest to the largest value of the irrigation deficit. Then, different percentiles of the irrigation deficit were selected and the mean and standard deviation ($\sigma$) value of each objective were calculated and reported in Table~\ref{tab:stadísticas_resumen}.

\begin{table}[h!]
\renewcommand{\tabcolsep}{8pt}
\centering
\caption{Mean and standard deviation of irrigation deficit and cost for the studied instance sizes\label{tab:stadísticas_resumen}}
\begin{tabular}{l r rr c rr}
\toprule
\multirow{2}{*}{Instance} & \multirow{2}{*}{Percentile} & \multicolumn{2}{c}{Irrigation deficit} & & \multicolumn{2}{c}{Cost} \\ 
\cmidrule{3-4} \cmidrule{6-7}
 & & Mean & $\sigma$ & & Mean & $\sigma$ \\ 
 \midrule
\multirow{4}{*}{Small} 
 & 10 & 16.33 & 2.45 & & 68.05 & 18.29 \\ 
 & 25 & 24.02 & 8.88 & & 56.68 & 16.44 \\ 
 & 50 & 79.91 & 72.55 & & 40.08 & 21.12 \\ 
 & 60 & 128.54 & 129.00 & & 35.25 & 22.11 \\ \midrule
\multirow{4}{*}{Medium} 
 & 10 & 90.23 & 8.55 & & 210.47 & 68.27 \\ 
 & 25 & 204.82 & 121.58 & & 187.55 & 59.80 \\ 
 & 50 & 502.62 & 356.58 & & 144.46 & 63.64 \\ 
 & 60 & 673.45 & 506.68 & & 130.01 & 66.60 \\ \midrule
\multirow{4}{*}{Large} 
 & 10 & 1147.91 & 276.00 & & 547.33 & 233.00 \\ 
 & 25 & 2026.75 & 848.51 & & 470.31 & 188.10 \\ 
 & 50 & 3758.18 & 2002.25 & & 374.76 & 170.44 \\ 
 & 60 & 4511.13 & 2495.09 & & 341.77 & 172.38 \\ \bottomrule
\end{tabular}
\end{table}

Table~\ref{tab:stadísticas_resumen} summarizes the trade-off between irrigation deficit and cost for the studied instance sizes. 
As expected, solutions with lower irrigation deficit (percentiles 10 and 25) are associated with higher costs, while relaxing irrigation balance (percentiles 50 and 60) leads to a progressive reduction in cost. 
This trend is consistent for small, medium, and large instances, although the magnitude of both objectives increases with problem size. 
Furthermore, the standard deviations grow substantially in larger instances, indicating greater variability and sensitivity of the solutions in more complex scenarios. 
Overall, the range between percentiles 25 and 50 appears to offer the most balanced compromise, maintaining reasonable irrigation balance while keeping costs at moderate levels.

From the results, we can observe, as expected, the trade-off between irrigation deficit and cost. As we move to percentiles with lower irrigation deficit, the associated costs increase.

\subsection{Comparison with greedy}

This section presents the performance of the greedy algorithm individually, as well as a comparison against the evolutionary algorithm.

\begin{figure}[h]
\centering
    \includegraphics[width=0.85\linewidth]{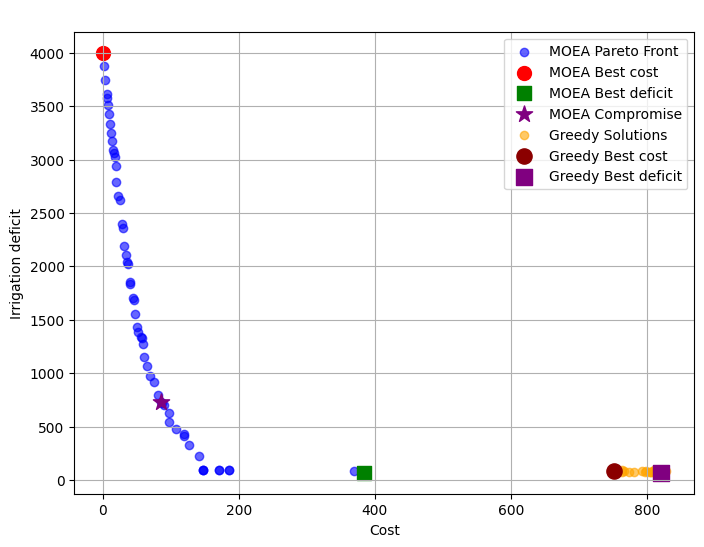}
    \caption{Solutions obtained by the greedy and the MOEA for the medium instance.}
\label{fig:greedy-MOEA}
\end{figure}

From 30 independent executions of the greedy algorithm on the medium-sized problem ($20$$\times$$20$), the results shown in Table~\ref{tab:resultadosGreedyMOEA} were obtained. A visual inspection of the results is presented in Fig.~\ref{fig:greedy-MOEA}

When comparing these results with Table~\ref{tab:stadísticas_resumen}, which describe the statistics of the $20$$\times$$20$ instance under the best configuration, we see that while the evolutionary algorithm does not drastically outperform the greedy algorithm in terms of irrigation deficit, it achieved a minimum value of 67.29 (compared to 68.11 for greedy), with an average of 90.23 at the 10th percentile (ordered by lower irrigation deficit). What is particularly noteworthy is that the evolutionary algorithm reduced the cost of greedy by a factor of four. Specifically, the average cost in the 10th percentile (ordered by irrigation deficit) was 210.47, with a minimum of 147, compared to the much higher values obtained by greedy. This highlights the essential role of crossover and mutation operators in exploring the solution space and minimizing the number of sprinklers, especially with techniques such as sprinkler merging, relocation, and isolated placement.

\begin{table}[h]
\setlength{\tabcolsep}{2.25pt}
\centering
\caption{Comparison of Greedy and MOEA results for the $20$$\times$$20$ instance}
\label{tab:resultadosGreedyMOEA}
\begin{tabular}{l rrr rrr}
\toprule
\multirow{2}{*}{\textit{Metric}} 
  & \multicolumn{3}{c}{\textit{Greedy}} 
  & \multicolumn{3}{c}{\textit{MOEA}} \\
\cmidrule(lr){2-4}\cmidrule(lr){5-7}
 & \textit{Best cost} & \textit{Best deficit} & \textit{Average}
 & \textit{Best cost} & \textit{Best deficit} & \textit{Compromise} \\
\midrule
Irrigation deficit & 84.73  & 68.11  & 79.14  & 4000.00 & 67.29  & 729.05 \\
Cost               & 751.00 & 821.00 & 834.41 & 0.00    & 384.00 & 86.00  \\
\bottomrule
\end{tabular}
\end{table}

The comparison highlights clear differences between the greedy approach and the MOEA. The greedy algorithm provides relatively consistent results, with average values of approximately 79 for irrigation deficit and 834 for cost. Its best solutions achieve either a slightly reduced deficit (68.11 with a cost of 821) or a slightly reduced cost (751 with a deficit of 84.73), showing that greedy search remains confined to a narrow band of trade-offs.

By contrast, the MOEA explores a much wider region of the solution space. While its best cost solution (0 cost, deficit of 4000) is not practically useful, it demonstrates the algorithm’s ability to capture extreme trade-offs. More relevant are the best deficit solution of the MOEA (67.29 with a cost of 384) and compromise solution (729.05 with a cost of 86), which dominate the greedy outcomes by providing substantially lower costs for comparable or only moderately worse irrigation deficits. These results illustrate the value of multiobjective evolutionary search in identifying diverse and competitive trade-offs that a greedy approach cannot reach.

\newpage
\section{Conclusions and future work}
\label{sec:conclusions}

The efficient management of irrigation systems is a central challenge for sustainable agriculture, where water scarcity and production costs must be carefully balanced. This article contributes to the field by formulating the irrigation scheduling and sprinkler allocation problem as a multiobjective optimization model and by devising a MOEA to address it. The proposed approach provides a flexible representation of the field and irrigation decisions, enabling the exploration of trade-offs between hydric balance and cost. In doing so, it demonstrates the potential of computational intelligence techniques to design smarter and more sustainable irrigation strategies.

The experimental evaluation showed that the proposed method consistently outperforms a greedy baseline. In particular, it was able to achieve irrigation deficits comparable to the best greedy solutions while reducing costs by more than 50\%. Moreover, the MOEA identified compromise solutions that extend the range of trade-offs beyond those attainable with heuristic methods, highlighting the value of evolutionary search for supporting decision-making in irrigation management.

Future work will explore several promising directions. First, extending the model to include additional real-world constraints, such as energy consumption of pumps and seasonal variations in crop water demand, would increase its applicability. Second, incorporating uncertainty explicitly into the optimization framework—through stochastic or robust approaches—could improve the resilience of the solutions under variable climate and soil conditions. 
Third, hybridizing evolutionary algorithms with machine learning techniques may enable more accurate prediction of water needs and faster convergence toward high-quality solutions. 
Finally, field validation and pilot implementations will be essential to assess the practical feasibility and impact of the proposed methods, bridging the gap between simulation-based studies and real agricultural environments.

\bibliographystyle{splncs04} 
\bibliography{ref}

\end{document}